\documentclass{article}
\PassOptionsToPackage{numbers,sort&compress}{natbib}
\usepackage[dblblindworkshop,final]{neurips_2026}
\workshoptitle{SLMs for Agentic Systems, Paris, France, 2026}

\usepackage[utf8]{inputenc}
\usepackage[T1]{fontenc}
\usepackage{hyperref}
\usepackage{url}
\usepackage{booktabs}
\usepackage{amsfonts}
\usepackage{amsmath,amssymb}
\usepackage{microtype}
\usepackage{xcolor}
\usepackage{graphicx}
\usepackage{caption}
\usepackage{titlesec}
\titlespacing*{\section}{0pt}{7pt plus 2pt minus 2pt}{4pt}
\titlespacing*{\paragraph}{0pt}{5pt plus 1pt minus 1pt}{0.6em}

\newcommand{\dPPL}{\Delta\mathrm{PPL}}

\title{A Calibrated Canary: Per-Input Verification for\\Sub-8-Bit KV Compression in On-Device Agents}

\author{%
  Dev Patel$^{*1,2}$ \And Krrish Bhagat$^{*1,2}$ \And
  Meet Purohit$^{*1,2}$ \And Shis Maheta$^{*1,2}$ \AND
  $^{1}$Flowlytix AI Solutions LLP \\
  $^{2}$R.N.G.\ Patel Institute of Technology \\
  \texttt{devp7967@gmail.com}, \texttt{krrishbhagat7201@gmail.com} \\
  \texttt{meetrajpurohit0221@gmail.com}, \texttt{shismehta77@gmail.com} \\
  $^{*}$Equal contribution. Authors are listed alphabetically by first name.
}

\begin{document}
\maketitle

\begin{abstract}
An on-device agent's standing memory cost is its key--value (KV) cache, and
compressing it below 8 bits is free on one model and catastrophic on another.
Per-model schemes are indexed by model and cannot adapt to the input; with
weights fixed, tool-call traces are the safest input for two Llama models and
the most damaging for Qwen2.5-3B. We run one probe forward that applies INT4 to
the live input and calibrate it: damage tracks the reading by a measured ratio
$\kappa$, so a declared quality budget $q$ sets the threshold $\kappa q$. On 75
cells the gate holds $74/75$ inside a $1.2\%$ budget against $57/75$ for a fixed
fuse, at $1.94\times$ compression. This is in-sample (refitting $\kappa$ with a model held out gives
$67$--$72/75$), and it matches rather than
beats a hindsight-tuned threshold or a static per-model policy. A probe that
stops early costs $54\%$ of a full one. Two results are negative: a graded
ladder adds at most $0.02\times$, and the gate declines compression it had
measured as safe.
\end{abstract}

\section{Why per-input, and why on-device}

An agent session is not a chat turn. Multi-step tool use accumulates KV state
across calls, prefix caching makes it persistent rather than transient, and
concurrent contexts multiply it: the cache is live for minutes and reused
dozens of times. For a decoder-only model it grows as
\begin{equation}
  M_{\mathrm{KV}} = 2\,L\,H_{\mathrm{kv}}\,d_h\,T\,b ,
  \label{eq:kv}
\end{equation}
with $L$ layers, $H_{\mathrm{kv}}$ KV heads, head dimension $d_h$, context $T$
and $b$ bytes per element -- on a 12\,GB device the binding constraint well
before the weights are.

Sub-8-bit KV quantization is the obvious lever \citep{kivi,kvquant} and it is
not uniformly safe. The prevailing response is to decide offline: KVTuner
searches layer-wise precision per model, reporting nearly-lossless $3.25$-bit
for Llama-3.1-8B but $4.0$-bit for sensitive models such as Qwen2.5-7B
\citep{kvtuner}; QAQ and KVQuant adapt precision per KV pair with outlier
handling \citep{qaq,kvquant}; eviction discards tokens outright
\citep{streaming}; \emph{Don't Waste Bits!} learns a controller over
token-level saliency on-device at exactly our model scale \citep{dwb}; and a
concurrent ``role probe'' \citep{rolefilter} is, despite the name, a
classifier trained offline over a window of token identities (its main
experiments use a structural parser) rather than a measurement of realized
damage. These work. Our objection is not that they fail but that they
are indexed by model, and so cannot represent a quantity that changes with the
request being served. CompilerKV states the assumption plainly: the mapping
from prompt-level risk to a safe retention threshold ``is a property of the
calibration distribution, not any individual prompt'' \citep{compilerkv}. That
assumption does not hold on our grid. We run none of these per-model schemes:
the only per-model comparator here is a static policy built from our own
measurements (App.~\ref{app:robust}). Verification during inference is also live ---
VeriCache drafts with a compressed cache and verifies against the full cache in
host memory, reaching identical outputs at up to $4\times$ full-KV throughput
\citep{vericache} --- but it pursues losslessness and retains the full cache;
ours selects a policy, retains nothing, and runs once before committing, which
matters exactly where a full-precision copy is what you cannot afford.

\section{Method}
\label{sec:method}

\paragraph{The probe.} Before committing to a lossy policy, run one forward
pass with the candidate degradation applied to the actual input and record the
relative perplexity change. Call it the reading $r$. It costs one prefill,
needs no labels and no calibration corpus, and measures model and input
jointly.

\paragraph{The policies.} Probe and policies quantise K and V identically:
symmetric abs-max integers, one fp16 scale per group of 32 channels along the
head dimension, per token and per KV head, with no zero-point; the cache is
dequantised to fp16 for attention. The \emph{probe} stores every K and V vector
of every layer in INT4 and exempts nothing. The \emph{deployed policy} (rung 0,
``the full INT4 policy'') is tiered: in each layer tokens are ranked by an
importance score (recency, hidden-state change, attention received, entropy and
a chunk-boundary term; the first four tokens always rank first), the top $3\%$
stay in FP16 ($10\%$ in the first and last $12\%$ of layers), and the rest split
$70\%$ INT8 and $30\%$ INT4, so INT4 holds about $27$--$29\%$ of tokens, not all
of them. The \emph{INT8 floor} keeps the same FP16 tokens and stores every other
token in INT8. No token is merged or evicted at 4K. The compression ratio is the
FP16 K and V bytes of the full sequence divided by the bytes actually stored
(FP16 tier, packed integers and fp16 scales, summed over layers): $2.07\times$
for rung 0 and $1.80\times$ for the floor, and the fuse's $2.01\times$ is a mix
of the two. It is a storage ratio only; the dequantised working copy is not
counted.

\paragraph{Calibration.} Realized degradation scales with $r$, so
$\widehat{\dPPL} = r/\kappa$. Fitting $\kappa$ only on cells the gate
left uncompressed would be circular -- those are selected for low readings --
so we ran the full INT4 policy on all 75 cells regardless of reading. These
cells give the per-model values, $2.93$ (Nemo-12B) to $13.0$ (Qwen2.5-3B;
App.~\ref{app:base}), and the fit statistics below; the deployed $\kappa$ was
not fit on them.
Qwen's outlier is mechanical: the probe applies uniform INT4, catastrophic for
it, while the gated policy keeps most tokens above INT4 -- probe and policy
diverge most where a model is fragile.

The gate needs a \emph{lower bound} on $\kappa$, not an accurate value:
while $\kappa_{\text{deployed}} \le \kappa_{\text{true}}$, $r/\kappa$
over-estimates damage and the decision is conservative \emph{in expectation}
-- not per cell, since $\kappa$ is a regression slope and cells scatter around
it, which is why adherence is $88$--$100\%$ rather than $100\%$. We
therefore deploy $\kappa = 2.684$, the lower end of the $95\%$ confidence
interval of an earlier fit, rather than that fit's $2.948$ point estimate ---
which sits \emph{above} Nemo-12B's $2.93$ and would break the property on our own
grid. $2.684$ is below every per-model value from the 75 cells, so the guarantee
holds on every model we measured; substituting it for true per-model values changes $3$--$6$ of 75
gate decisions depending on budget ($6$--$10$ if the graded ladder is used),
none of them permissive. The earlier fit is a through-origin fit to $55$ ungated
cells from a previous campaign (WikiText-2 and PG-19, 1K--16K tokens, eight
models, no Qwen2.5-3B); $12$ of its cells match a grid cell in model, corpus,
length and seed, but were run under earlier code. We chose the bound over the
point estimate after seeing the per-model values above, so the $74/75$ below is
not a held-out result.

Fit quality is modest, and a bound is what we claim: pooled $R^2$ is $0.61$
over all 75 cells ($0.84$ without Qwen) and within-model $R^2$ is $0.20$--$0.66$
(App.~\ref{app:base}). Nemo's low value reflects near-constant readings, not a
failed relationship.

\paragraph{From hand-set threshold to declared budget.} With $\kappa$ measured, the threshold
stops being hand-set. An operator declares $q$; the gate applies the full INT4
policy when $r/\kappa < q$ and otherwise floors at INT8. The threshold
$\kappa q$ is derived and logged, never typed. We also built a graded version,
$\mathrm{rung}(r,q) = \min\{\ell : r/\kappa < m_\ell q\}$ with
$m = (1,2,5,\infty)$, where rung 1 halves INT4 exposure and rungs 2--3 floor at
INT8; the trailing $\infty$ makes rung 3 the fallback when no lower rung
qualifies, as on every fragile cell.
\S\ref{sec:results} shows the ladder is not worth its cost, so the binary form
above is what we recommend.

\section{Results}
\label{sec:results}

All measurements use one 12\,GB consumer GPU (NVIDIA GeForce RTX 5070) with the
whole model resident on it and no CPU or disk offload. Weights are fp16 for Llama-3.2-1B, Gemma-2-2B and
Qwen2.5-3B and 4-bit NF4 (double-quantised, fp16 compute) for Llama-3.1-8B,
Mistral-Nemo-12B and StarCoder2-7B, which do not fit the card at 16 bits; the
KV cache under study is fp16 before compression. Readings for the NF4 models are
relative to their own NF4 baseline, so weight quantization may shift their
absolute sensitivity and $\kappa$ ($3.13$, $2.93$); we did not measure that
effect. Contexts reach 16K, and eleven
checkpoints of 0.5B--12B parameters over five corpora at 4K, with PG-19 for the 16K runs;
App.~\ref{app:models} lists them with dimensions, corpora and gate results.
Each clears a patched-path exactness gate before
any compressed result from it is admitted: ten measure $0.0000\%$ against the
unmodified reference forward and Gemma-2-2B measures $0.028$--$0.037\%$, from
chunked soft-capped attention numerics, all inside a $0.1\%$ bar.

\begin{figure}[t]
\centering
\includegraphics[width=\linewidth]{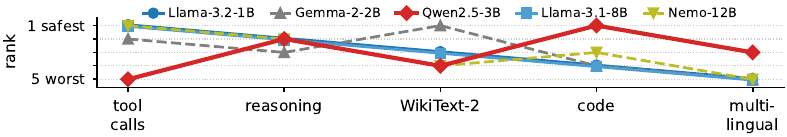}
\caption{The corpus ordering is a property of the model, not of the corpus.
Rank of each corpus by canary reading within each model ($1$ = safest). The
two Llama models rank all five corpora identically -- their lines coincide and
are offset by $\pm0.06$ rank so both remain visible -- while Qwen2.5-3B crosses
every other line, making code its \emph{safest} input and tool-call traces its
most damaging. Ranks come from unrounded readings, which breaks Nemo-12B's
reasoning/code tie; absolute readings in App.~\ref{app:base}.}
\label{fig:inversion}
\end{figure}

\paragraph{Fragility depends on the input, and the dependence is
model-specific.} Fig.~\ref{fig:inversion} holds weights fixed and varies only
the corpus. The reading moves $7.9$\,pp ($2.4\times$) on Llama-3.2-1B and
$3.8$\,pp ($6.7\times$) on Llama-3.1-8B. It is not uniform: Mistral-Nemo-12B
is flat (range $1.7$\,pp, all readings $\le 1.3\%$), so input sensitivity is
itself a per-model property. The load-bearing observation is the ordering. It
is shared inside a family -- the two Llama models rank all five corpora
identically -- but not across families, and Qwen2.5-3B inverts it: tool-call
traces are the Llamas' safest input and Qwen's most damaging ($1303\%$),
while code, Qwen's safest ($500\%$), is second-worst for the Llamas. A
per-model policy cannot capture a $6.7\times$ within-model spread; a
per-corpus policy cannot capture an ordering that reverses for one family.
This bears on agentic deployment directly: the input class an agent emits most
is the one whose safety varies most between candidate models.

A reader should ask whether the reading merely tracks corpus difficulty. The
cleanest test needs no correlation coefficient: hold difficulty roughly fixed
and see whether the reading follows. Code and tool-call traces are the two
easiest corpora for almost every model in our grid (App.~\ref{app:base}), yet
they sit at opposite ends of the reading. Code is the second-easiest input for
Llama-3.2-1B, Gemma-2-2B, Llama-3.1-8B and Nemo-12B, and draws the
\emph{second-most-damaging} reading on the first three of those; for
Qwen2.5-3B it is both the easiest input and the safest. Tool calls invert the
same way -- near-easiest everywhere, safest for three models (Llama-3.2-1B, Llama-3.1-8B,
Nemo-12B; second-safest for Gemma-2-2B, where WikiText-2 reads lower), and the
single most damaging input for Qwen. Same corpus, opposite relation to difficulty, in
two families. That rests on one model: without Qwen2.5-3B the other four agree
that tool calls are near-easiest and safest (reading ranks $1,1,1,2$ of $5$),
and Gemma-2-2B, the only other non-Llama family, shows only a weak baseline
correlation. Rank correlations
between baseline and reading ($+0.85$ Nemo-12B, $+0.70$ both Llamas, $+0.30$
Qwen2.5-3B, $-0.10$ Gemma-2-2B) point the same way, but with $n{=}5$ corpora they are indicative
only and the argument does not rest on them.

\paragraph{Calibration is what earns the adherence; the ladder is not.}
Table~\ref{tab:adherence} is in-sample: $\kappa$'s bound was set against this
grid (\S\ref{sec:method}). Refitting the bound with each model left out gives
$72/75$ at $q{=}1.2\%$ when Qwen2.5-3B is kept out of the fit and $67/75$ when it
is in, its $\kappa$ of $13$ making the bound far too permissive for the Llama
models (App.~\ref{app:robust}). It separates two things the calibrated gate does at once.
A fixed fuse cannot see $q$, so comparing against it alone would credit the
whole gain to our design. The middle arm isolates the part that matters: the
same calibrated threshold $\kappa q$, but binary --- rung 0 if
$r/\kappa < q$, otherwise the INT8 floor, with no intermediate rung. It
captures the entire improvement, taking $q{=}1.2\%$ adherence from $76\%$ to
$99\%$ at $2.01\times \rightarrow 1.94\times$. The ladder on top trades
adherence for a little compression, and the trade is poor: at the tightest
budget it gives up two cells ($66/75$ against $68/75$) for $+0.01\times$,
because rung 1 compresses where the floor would have held; at the looser two it
holds adherence and gains $+0.01$--$0.02\times$. Set against that, its interior
boundaries give readings more edges to straddle -- two cells flap a rung
boundary at $q{=}1.2\%$ where the binary gate is stable (\S\ref{sec:notcaught}).
We recommend the binary calibrated gate.

A natural next question is how $\kappa q$ compares to a threshold someone tuned
by hand. Sweeping every fixed reading threshold and keeping the best in
hindsight, $\kappa q$ lands within one cell and $0.01\times$ of the oracle at
$q{=}1.2\%$ ($74/75$ at $1.94\times$ versus $75/75$ at $1.93\times$) and
matches it at $q{=}3.0\%$. At $q{=}0.5\%$ the oracle degenerates -- the best
fixed threshold floors every cell, buying $75/75$ by giving up adaptive
compression entirely ($1.80\times$), where $\kappa q$ keeps $1.90\times$ for
$68/75$. Calibration recovers hand-tuning without the hindsight, which is the
point: $\kappa$ tells an operator what to set. It does not beat a static
per-model policy (rung 0 on a model only if it met the budget on all four other
corpora): at $q{=}1.2\%$ that scores $75/75$ at $1.91\times$ against the gate's
$74/75$ at $1.94\times$, and at $q{=}0.5\%$ it floors everything for $75/75$ at
$1.80\times$ against $68/75$ at $1.90\times$. On this grid input-dependence buys
no adherence over a per-model policy; the contribution is a threshold derived
from a declared budget.

\begin{table}[t]
\centering\footnotesize
\caption{Paired budget adherence, 75 cells (5 models $\times$ 5 corpora
$\times$ 3 seeds, 4K), all arms from the deployed $\kappa{=}2.684$ and the
identical probe reading. \emph{Fuse}: fixed $25\%$ reading threshold, binary.
\emph{Calibrated}: threshold $\kappa q$, binary. \emph{Ladder}: threshold
$\kappa q$, four rungs. The fuse's compression is constant across budgets by
construction --- a fixed threshold does not see $q$. Arms are scored from
measured outcomes, not simulated (App.~\ref{app:robust}).}
\label{tab:adherence}
\begin{tabular}{lcccccc}
\toprule
Budget $q$ & \multicolumn{3}{c}{Cells within budget} & \multicolumn{3}{c}{Mean compression}\\
\cmidrule(lr){2-4}\cmidrule(lr){5-7}
 & Fuse & \textbf{Calibrated} & Ladder & Fuse & \textbf{Calibrated} & Ladder\\
\midrule
$0.5\%$ & 39/75 (52\%) & \textbf{68/75 (91\%)} & 66/75 (88\%) & $2.01\times$ & $\mathbf{1.90\times}$ & $1.91\times$\\
$1.2\%$ & 57/75 (76\%) & \textbf{74/75 (99\%)} & 74/75 (99\%) & $2.01\times$ & $\mathbf{1.94\times}$ & $1.95\times$\\
$3.0\%$ & 71/75 (95\%) & \textbf{75/75 (100\%)} & 75/75 (100\%) & $2.01\times$ & $\mathbf{1.98\times}$ & $2.00\times$\\
\bottomrule
\end{tabular}
\end{table}

\paragraph{The probe responds to fragility that offline statistics miss.}
A controlled outlier-injection study, reported separately, finds that the
reading tracks induced fragility across $14$--$71\times$ where the corresponding
INT4 reconstruction error moves only $1.05$--$1.09\times$: the reading responds
to damage the cached-tensor statistics do not see.

\paragraph{Below 4 bits, fragility stops being one family's problem.}
Applied uniformly, INT3 costs Llama-3.2-1B $114\%$ perplexity and Gemma-2-2B
$11.6\%$ -- both are fine at INT8 -- and a naive per-channel 2-bit scheme
costs $549$--$4084\%$ across every model tested. The probe reads all of it,
but under uniform application probe and policy are the same operation, so this
validates the measurement path, not the predictor. Gating converts those into
$\le\!0.06\%$ at $1.80\times$ by \emph{retreating} to INT8, so the probe prevents
a regression rather than unlocking $4$--$8\times$; and our 2-bit scheme omits
the residual full-precision window of published systems, so these numbers
describe naive 2-bit. Concurrent work reaching 2-bit by offline rotation likewise
reports naive INT2 collapse \citep{oscar}.

\paragraph{Truncating the probe is cheap, and not free.} One prefill per
request is the dominant cost, and probing only a prefix cuts it. On a 36-cell 4K
grid fixed in advance, at $q{=}1.2\%$ a $512$-token probe costs $15\%$ of the
full probe but two of its five disagreements with the full-context decision are
\emph{permissive} (more aggressive than the full probe), while $2048$ tokens
reproduce all $36$. The catch is the long end: on the thinner 16K grid (10
cells) no truncation we tested was free of permissive disagreement
(App.~\ref{app:trunc}). Truncation alone is a cost optimisation with a measured
safety price.

\paragraph{The gate needs a side, not a value.} The gate needs only which side
of $\kappa q$ the reading falls on, and most inputs are nowhere near it:
Qwen2.5-3B reads $1303\%$ where $\kappa q$ at $q{=}1.2\%$ is $3.22$\,pp. So read
a prefix, bracket where the full reading can still land (the measured range of
full minus prefix, per model and truncation depth), and stop once the bracket
lies on one side. Brackets are fit leave-one-corpus-out: on four corpora and
measured on the fifth. Timed end to end over the 75 cells, the probe costs
$54.1\%$ of a full probe at $q{=}1.2\%$ ($1.006$\,s $\rightarrow$ $0.594$\,s) and
agrees with the full-context decision on $74/75$ cells with \emph{no} permissive
disagreement; at $q{=}3.0\%$ it costs $45.2\%$ ($75/75$), and at $q{=}0.5\%$
$67.5\%$ with one permissive cell. Weighting by total time rather than per-request
ratios moves the $1.2\%$ saving from $45.9\%$ to $40.9\%$. Two honest costs:
inputs near $\kappa q$ pay the full price, which is correct, and brackets need
calibrating per model \emph{and} per input distribution --- brackets fit on
PG-19 alone give seven permissive decisions across the same $225$ pairs.

\section{What the canary does not catch}
\label{sec:notcaught}

\paragraph{It declines compression it has already measured as safe.}
Gemma-2-2B under uniform INT4 measures $+0.54\%$ $\dPPL$, inside a $1.2\%$
budget, at $3.56\times$. The gate reads $0.57\%$, correctly decides to compress,
and delivers $2.07\times$ -- because its compressed setting is the tiered
policy, not uniform low-tier. That leaves $1.72\times$ on the table; extending
the policy space below the full INT4 tier is the obvious fix.

\paragraph{The threshold can land inside the probe's own noise.} A stability
grid of six cells --- Llama-3.2-1B, Gemma-2-2B and Qwen2.5-3B $\times$
tool calls and WikiText-2, at 4K, fixed in advance --- was re-probed at ten
slice offsets each, $60$ probes in all. Across the four non-fragile cells the
reading standard deviation is $0.45$--$1.94$\,pp. Whether that matters depends
on where the budget puts $\kappa q$ relative to the readings, and it is not
monotone in $q$: at $q{=}1.2\%$ every cell sits at least $2.1\sigma$ from the
threshold and none flaps, but at $q{=}0.5\%$ and $q{=}3.0\%$ the
nearest cell is $0.24\sigma$ and $0.22\sigma$ away and two of the six flap,
selecting different decisions on different slices of the same input. The
graded ladder is worse, since its interior boundaries give readings more edges
to straddle: two cells flap a rung boundary at $q{=}1.2\%$ where the binary
gate is stable, and the flap is not free -- rung 1 held budget on $4/5$ of
those cells against $10/10$ for rung~2.

\paragraph{Perplexity is a poor proxy for behaviour.} Reading a behavioural
signal instead -- greedy-token divergence between clean and compressed
continuations -- over a grid of 45 cells (5 models $\times$ 3 corpora $\times$
3 seeds, fixed in advance) shows that of the 25 the perplexity gate rates
safe, 16 change more than $20\%$ of generated tokens, median first divergence
at token $20$ of $48$; Mistral-Nemo on tool traces reads $-0.4\%$ perplexity,
better than baseline, while $32\%$ of its tokens differ. Concurrent work reports
the sharper version for safety alignment \citep{aligncollapse}.
Two qualifications keep us honest. Greedy divergence cascades, so
first-divergence position is sounder than the raw percentage. And our one
\emph{functional} check was uninformative: JSON validity applies to the $15$
tool-call cells, and in all $15$ the \emph{uncompressed} continuation was
already invalid at $48$ greedy tokens, so nothing remained for compression to
break -- zero breakage here is vacuous, not reassuring, and a usable
functional gate needs generations long enough to close the object.
Divergence is not automatically damage. The narrow claim is that the probe
mechanism is metric-agnostic: gate on what the deployment cares about, not on
perplexity.

\paragraph{At INT4, a model-name heuristic would match us.} Every fragile model
on our grid is Qwen2.5, at three scales. Of the non-Qwen candidates screened,
DeepSeek-7B passed the gate and is robust and two failed it; Qwen3-4B is
robust, so the effect is specific to one generation rather than one vendor, and
elevated Qwen2.5 sensitivity is independently reported \citep{kvtuner}. We
concede the point: at INT4 a per-family lookup reproduces our separation here.
It would not survive Fig.~\ref{fig:inversion}, nor the sub-8-bit regime where
every model is fragile.

\section{Limitations and conclusion}

Single 12\,GB GPU, $\le$16K context, 0.5B--12B parameters, so no claim about
30B or 70B models; no 128K+, no multi-batch, no fused dequantization kernels.
Quality is measured by perplexity alone, apart from one greedy-divergence probe;
there is no task-level or agent metric. No latency, throughput or memory result
is reported for the compressed cache, so no speedup is claimed (the probe
timings in \S\ref{sec:results} concern the probe only). The tool-call ordering
rests on one model, Qwen2.5-3B. Further: eight model/context
configurations exceed the card at prefill and are reported as not measurable
rather than asterisked (App.~\ref{app:models}). The probe costs memory as well as time -- peak prefill
is binding -- and amortizes only when the cache is reused, favouring persistent
agent contexts. It verifies the prompt in hand, not the one arriving twelve
tool calls later. Only five models received full policy runs, so $\kappa$'s
held-out set is $n{=}4$: indicative, not validation. Our tool-call corpus is
synthetic, largely single-turn function-calling data; real agent traces
interleave tool results, errors and accumulated state, are longer and more
heterogeneous, and whether the corpus ordering survives that shift is untested. What the paper
offers is a budget-derived threshold, not a demonstrated advantage over
per-model tuning: the calibrated gate matches a hindsight-tuned threshold and a
static per-model policy on our grid, its headline counts are in-sample, and
per-input verification is untested on inputs outside the five corpora.

\appendix
\section{Checkpoints}
\label{app:models}
The eleven checkpoints admitted to the grid, with layer count $L$, KV heads
$H_{\mathrm{kv}}$, head dimension $d_h$, and the V0 exactness gate result
(max $|\dPPL|$ against the unmodified reference forward; bar is $0.1\%$).
The five marked $\star$ received the full policy runs behind
Fig.~\ref{fig:inversion} and Table~\ref{tab:adherence}.

\begin{center}\footnotesize
\begin{tabular}{llcccc}
\toprule
Checkpoint & Ref. & $L$ & $H_{\mathrm{kv}}$ & $d_h$ & V0 max $|\dPPL|$\\
\midrule
Llama-3.2-1B-Instruct $\star$      & \citep{llama3}     & 16 & 8  & 64  & $0.0000\%$\\
StableLM-2-1.6B-Chat               & \citep{stablelm}   & 24 & 32 & 64  & $0.0000\%$\\
Gemma-2-2B-it $\star$              & \citep{gemma2}     & 26 & 4  & 256 & $0.0368\%$\\
Qwen2.5-0.5B-Instruct              & \citep{qwen25}     & 24 & 2  & 64  & $0.0000\%$\\
Qwen2.5-1.5B-Instruct              & \citep{qwen25}     & 28 & 2  & 128 & $0.0000\%$\\
Qwen2.5-3B-Instruct $\star$        & \citep{qwen25}     & 36 & 2  & 128 & $0.0000\%$\\
Qwen3-4B                           & \citep{qwen3}      & 36 & 8  & 128 & $0.0000\%$\\
Yi-1.5-6B-Chat                     & \citep{yi}         & 32 & 4  & 128 & $0.0000\%$\\
StarCoder2-7B (base)               & \citep{starcoder2} & 32 & 4  & 128 & $0.0000\%$\\
Llama-3.1-8B-Instruct $\star$      & \citep{llama3}     & 32 & 8  & 128 & $0.0000\%$\\
Mistral-Nemo-Instruct-2407 $\star$ & \citep{nemo}       & 40 & 8  & 128 & $0.0000\%$\\
\bottomrule
\end{tabular}
\end{center}

\noindent
DeepSeek-LLM-7B-Chat \citep{deepseekllm} is \emph{not} one of the eleven. It
was added later for the non-Qwen fragility screen of \S\ref{sec:notcaught},
passed the same gate at $0.0000\%$, and reads $2.9$--$5.4\%$ across four
corpora, i.e.\ robust. Two further candidates (OLMo-2-7B, Falcon3-7B) failed
the exactness gate and were dropped without any compressed result being
reported. We also implemented cosine-gated token fusion with its own merge
probe and removed it before the final system: measured against an identical
scorer and gate, it bought $+0.001\times$ compression for $3$--$6\times$ the
wall time. Eight model/context configurations exceeded the card's memory at
prefill; each was re-measured once under a preflight guard and recorded as
\emph{not measurable on 12\,GB} rather than reported with a spill caveat.
Corpora are WikiText-2 \citep{wikitext}, Glaive function-calling
traces \citep{glaive}, CodeParrot \citep{codeparrot}, Chinese Wikipedia
\citep{wikipedia}, and OpenThoughts reasoning traces \citep{openthoughts};
PG-19 \citep{pg19} is used only for the 16K probe-truncation runs.

\section{Readings and baseline difficulty}
\label{app:base}
Both halves of the dissociation argued in \S\ref{sec:results}, on one page.
The upper block is the mean canary reading (\% $\dPPL$, 4K, 3 seeds) plotted
as ranks in Fig.~\ref{fig:inversion}; the lower block is uncompressed
perplexity over the same slices, the difficulty control. Range is in
percentage points; a ratio is undefined where readings straddle zero. Ranges
and ratios quoted in the text are computed from unrounded values, so they need
not reproduce exactly from the rounded entries here. The rank correlation
$\rho$ between a model's baseline perplexity and its reading is reported for
completeness; with $n{=}5$ corpora none of these values is individually
distinguishable from zero, and no claim rests on them.

\begin{center}\small
\begin{tabular}{lccccc}
\toprule
Corpus & Llama-1B & Gemma-2B & Qwen2.5-3B & Llama-8B & Nemo-12B\\
\midrule
\multicolumn{6}{l}{\emph{Canary reading (\% $\dPPL$), uniform INT4 probe}}\\
tool calls   & 5.7 & 0.7 & 1303.2 & 0.7 & $-0.4$\\
reasoning    & 7.2 & 1.1 & 730.3 & 1.7 & 1.0\\
WikiText-2   & 9.5 & 0.5 & 1253.4 & 3.0 & 1.1\\
code         & 11.1 & 1.3 & 499.6 & 3.7 & 1.0\\
multilingual & 13.7 & 1.8 & 845.5 & 4.5 & 1.3\\
range        & 7.9\,pp & 1.3\,pp & 803.6\,pp & 3.8\,pp & 1.7\,pp\\
\midrule
\multicolumn{6}{l}{\emph{Uncompressed perplexity (difficulty control)}}\\
tool calls   & 2.68 & 2.47 & 3.16 & 2.43 & 2.18\\
reasoning    & 4.45 & 3.89 & 3.26 & 3.36 & 3.04\\
WikiText-2   & 11.60 & 31.40 & 7.44 & 6.99 & 19.70\\
code         & 3.76 & 2.72 & 2.44 & 2.72 & 2.39\\
multilingual & 22.27 & 24.70 & 11.17 & 10.00 & 7.10\\
\midrule
$\rho$(baseline, reading) & $+0.70$ & $-0.10$ & $+0.30$ & $+0.70$ & $+0.85$\\
\bottomrule
\end{tabular}
\end{center}

\paragraph{Calibration ratio and fit by model.} Per-model $\kappa$ (full INT4
policy, 4K, 15 cells each) and within-model $R^2$ of realized damage on reading;
pooled $R^2$ is $0.61$ ($0.84$ without Qwen).

\begin{center}\small
\begin{tabular}{lccccc}
\toprule
 & Llama-1B & Gemma-2B & Qwen2.5-3B & Llama-8B & Nemo-12B\\
\midrule
$\kappa$ & $4.09$ & $3.70$ & $13.0$ & $3.13$ & $2.93$\\
within-model $R^2$ & $0.66$ & $0.27$ & $0.20$ & $0.61$ & $0.20$\\
\bottomrule
\end{tabular}
\end{center}

\section{Robustness checks}
\label{app:robust}
All are assembled from outcomes already measured: every one of the 75 cells has
a measured rung-0 outcome and a measured INT8-floor outcome, so a decision is
scored by what it produced. No new run was made.

\paragraph{Leave-one-model-out $\kappa$.} The $95\%$ lower bound of the
through-origin fit is recomputed without the held-out model and applied to its
cells. With Qwen2.5-3B in the training set the bound is $6.4$--$6.5$ for the four
other folds (the Qwen fold, trained without it, gives $3.6$); with Qwen never in
the training set it is $2.8$--$3.7$. Cells within budget out of 75, and mean
compression:

\begin{center}\small
\begin{tabular}{lccc}
\toprule
$q$ & $0.5\%$ & $1.2\%$ & $3.0\%$\\
\midrule
Deployed $\kappa{=}2.684$ & 68 / $1.90\times$ & 74 / $1.94\times$ & 75 / $1.98\times$\\
Leave-one-model-out, Qwen in fit & 61 / $1.94\times$ & 67 / $1.98\times$ & 71 / $2.01\times$\\
Leave-one-model-out, Qwen never in fit & 65 / $1.92\times$ & 72 / $1.95\times$ & 75 / $1.98\times$\\
\bottomrule
\end{tabular}
\end{center}

\paragraph{Static baselines.} A static policy picks rung 0 or the INT8 floor
without a probe. \emph{Per model}: rung 0 only if it met the budget on every cell
of the other four corpora. \emph{Per model and corpus}: only if it met the budget
on every cell of the other two seeds. The hindsight rows choose the best static
policy on the same cells, an upper bound for any such rule.

\begin{center}\small
\begin{tabular}{lccc}
\toprule
Cells within budget / compression & $q{=}0.5\%$ & $q{=}1.2\%$ & $q{=}3.0\%$\\
\midrule
Calibrated gate & 68 / $1.90\times$ & 74 / $1.94\times$ & 75 / $1.98\times$\\
Fixed fuse & 39 / $2.01\times$ & 57 / $2.01\times$ & 71 / $2.01\times$\\
Static per model (leave-one-corpus-out) & 75 / $1.80\times$ & 75 / $1.91\times$ & 75 / $1.96\times$\\
Static per model and corpus (leave-one-seed-out) & 69 / $1.86\times$ & 73 / $1.94\times$ & 75 / $1.99\times$\\
Static per model, hindsight & 75 / $1.80\times$ & 75 / $1.91\times$ & 75 / $1.96\times$\\
Static per model and corpus, hindsight & 75 / $1.83\times$ & 75 / $1.93\times$ & 75 / $1.99\times$\\
\bottomrule
\end{tabular}
\end{center}

\noindent A per-model policy chosen on the other corpora matches the gate here,
so this grid shows no adherence advantage for per-input verification.

\paragraph{Tool-call ordering without Qwen2.5-3B.} By reading, tool calls rank
$1$, $1$, $1$ and $2$ of $5$ for Llama-3.2-1B, Llama-3.1-8B, Nemo-12B and
Gemma-2-2B, and are the easiest corpus by baseline perplexity for all four. Only
Qwen2.5-3B ranks them last by reading (rank $5$, difficulty rank $2$). The
inversion therefore rests on one model; Gemma-2-2B's rank correlation between
baseline and reading is $-0.10$.

\paragraph{Intervals.} Cluster bootstrap ($10{,}000$ resamples) over the 25
model$\times$corpus clusters, since the three seeds of a cell are not
independent. Adherence, with the calibrated-minus-fuse difference in points.
The interval at $q{=}3.0\%$ is degenerate for the gate because it has no
violations to resample.

\begin{center}\small
\begin{tabular}{lccc}
\toprule
$q$ & Gate & Fuse & Difference\\
\midrule
$0.5\%$ & $90.7$ [$84.0$, $97.3$] & $52.0$ [$36.0$, $68.0$] & $+38.7$ [$+21.3$, $+56.0$]\\
$1.2\%$ & $98.7$ [$96.0$, $100$] & $76.0$ [$60.0$, $89.3$] & $+22.7$ [$+9.3$, $+38.7$]\\
$3.0\%$ & $100$ [$100$, $100$] & $94.7$ [$86.7$, $100$] & $+5.3$ [$0.0$, $+13.3$]\\
\bottomrule
\end{tabular}
\end{center}

\section{Probe truncation details}
\label{app:trunc}
The 4K grid is 36 cells: Gemma-2-2B, Qwen2.5-3B, Llama-3.1-8B and Nemo-12B
$\times$ tool calls, code and WikiText-2 $\times$ 3 seeds. At $q{=}1.2\%$ a
$512$-token probe costs $15\%$ of the full probe and reproduces the
full-context decision on $31/36$ cells, with $2$ of the $5$ disagreements
permissive; $1024$ tokens give $35/36$ with one permissive, and $2048$ reproduce
all $36$ with none. The probe needs a roughly fixed token count rather than a
fixed fraction: $2048$ tokens are half of a 4K prefill but an eighth of a 16K
one, so relative cost falls as context grows. The 16K grid has 10 of a possible
12 cells (Llama-3.2-1B and Gemma-2-2B $\times$ tool calls and WikiText-2 $\times$
3 seeds; two Gemma tool-call runs exceeded the card and are excluded rather than
reported), and $2048$ tokens reproduce only $9/10$ decisions. Decision
agreement, not correlation, is the operational quantity: pooled $r{=}0.95$ is
inflated by one model orders of magnitude above the rest.

\section{Reproducibility}
\label{app:repro}
Every number here was produced by an instrumented harness that writes one CSV
row per measured cell, and every derived quantity is recomputed by a script
rather than transcribed --- an earlier draft carried figures that went stale
when the deployed $\kappa$ changed, having been copied once and never
regenerated.

The harness, the experiment scripts and the complete per-cell logs are
available from the authors on request.

\begin{center}\scriptsize
\setlength{\tabcolsep}{4pt}
\begin{tabular}{lll}
\toprule
Result & Script (\texttt{.py} elided) & Log (\texttt{results/})\\
\midrule
Fig.~\ref{fig:inversion}, App.~\ref{app:base} readings & \texttt{exp\_budget\_adherence --arm forcerung} & \texttt{exp\_forcerung.csv}\\
Table~\ref{tab:adherence} fuse arm & \texttt{exp\_budget\_adherence --arm fuse} & \texttt{exp\_budget\_fuse\_arm.csv}\\
Table~\ref{tab:adherence} ladder arm & \texttt{exp\_budget\_adherence --arm controller} & \texttt{exp\_budget\_adherence.csv}\\
Table~\ref{tab:adherence} INT8 floor & \texttt{\phantom{}\quad''\quad --arm forcerung --force-rung 2} & \texttt{exp\_forcerung\_int8.csv}\\
Calibrated arm, oracle sweep & \texttt{analyze\_arms} & (derived)\\
$\kappa$ fit, CI, per-model values & \texttt{t1\_kappa\_calibration} & \texttt{t1\_calibration.json}\\
Probe truncation & \texttt{exp\_probe\_truncation} & \texttt{exp\_probe\_truncation.csv}\\
Truncation agreement and cost & \texttt{analyze\_probe\_truncation} & (derived)\\
Early-exit brackets & \texttt{exp\_probe\_sampling} & \texttt{exp\_brackets\_corpora.csv}\\
Bracket generalisation (LOCO) & \texttt{analyze\_bracket\_generalization} & (derived)\\
Timed sequential probe & \texttt{exp\_sequential\_probe} & \texttt{exp\_sequential\_probe.csv}\\
Outlier injection & \texttt{exp\_injection\_dose} & \texttt{exp\_injection\_dose.csv}\\
Sub-8-bit gating & \texttt{exp\_sub8bit} & \texttt{exp\_sub8bit.csv}\\
Behavioural divergence, JSON & \texttt{exp\_metric\_disagreement} & \texttt{exp\_metric\_disagreement.csv}\\
Probe stability & \texttt{exp\_probe\_stability} & \texttt{exp\_probe\_stability.csv}\\
Non-Qwen fragility screen & \texttt{exp\_fragile\_screen} & \texttt{exp\_fragile\_screen.csv}\\
V0 gates and breadth & \texttt{phase\_runner} & \texttt{validation.csv}, \texttt{t8\_breadth.csv}\\
Not measurable on 12\,GB & \texttt{exp\_spill\_remediation} & \texttt{exp\_spill\_remediation.csv}\\
Robustness checks (App.~\ref{app:robust}) & \texttt{analyze\_camera\_ready} & \texttt{camera\_ready\_analyses.json}\\
Cosine-gated fusion (removed) & \texttt{exp\_fusion\_decision} & \texttt{exp\_fusion\_decision.csv}\\
\bottomrule
\end{tabular}
\end{center}

\noindent
Two files no reported number depends on also ship, so that the corrections
described here are checkable: the adherence sweep under the earlier
$\kappa{=}2.948$ estimate, and a quarantined first injection run whose baseline
never entered the patched path and whose reconstruction hook fired before
rotary, so it measured nothing.

\section{Use of large language models}
\label{app:llm}
An LLM was used substantially throughout: as an editorial critic (finding
internal inconsistencies, stale numbers and overclaims), to draft and revise
prose, and to write the experiment and analysis scripts under the authors'
direction. It proposed analyses that changed the conclusions --- the arm
decomposition in Table~\ref{tab:adherence} and the hindsight-oracle sweep among
them --- and surfaced related work for verification. Measurements come from the
harness of App.~\ref{app:repro} and are traceable to its logs; the authors set
the experimental design, verified every reported number against those logs,
made the framing and claim decisions, and take full responsibility for all
content, including any errors.

\newpage


\small
\begin{thebibliography}{9}\footnotesize
\bibitem{vericache} J.~Yao, S.~Shen, K.~Du, S.~Feng, D.~Seo, R.~Zhang, Y.~Huang,
Y.~Liu, S.~Lu, J.~Jiang. VeriCache: Turning lossy KV cache into lossless LLM
inference. arXiv:2605.17613, 2026.
\bibitem{kvtuner} X.~Li, Z.~Xing, Y.~Li, L.~Qu, H.-L.~Zhen, W.~Liu, Y.~Yao,
S.~J.~Pan, M.~Yuan. KVTuner: Sensitivity-aware layer-wise mixed-precision KV
cache quantization for efficient and nearly lossless LLM inference.
\emph{ICML}, 2025. arXiv:2502.04420.
\bibitem{qaq} S.~Dong, W.~Cheng, J.~Qin, W.~Wang. QAQ: Quality adaptive
quantization for LLM KV cache. arXiv:2403.04643, 2024.
\bibitem{dwb} S.~P.~Haeri~Boroujeni, N.~Mehrabi, P.~Woods, G.~Hillesheim,
A.~Razi. Don't waste bits! Adaptive KV-cache quantization for lightweight
on-device LLMs. \emph{CVPR}, 2026. arXiv:2604.04722.
\bibitem{rolefilter} S.~Mandal. Adaptive filtering of the KV cache: Diagnosing
and correcting structural-role bias in LLM inference. arXiv:2607.13205, 2026.
\bibitem{compilerkv} N.~Yang, C.~Wang, Y.~Liu, B.~Tian, H.~Zhang. CompilerKV:
Risk-adaptive KV compression via offline experience compilation.
arXiv:2602.08686, 2026.
\bibitem{aligncollapse} B.~C.~Xu, A.~Kumarappan, M.~Zhou. Alignment collapse
under KV cache quantization: Diagnosis and mitigation. arXiv:2606.09864, 2026.
\bibitem{oscar} Z.~Zhou, D.~Zhuang, J.~Li, Z.~Chen, S.~L.~Song,
B.~Athiwaratkun, X.~Wu. OSCAR: Offline spectral covariance-aware rotation for
2-bit KV cache quantization. arXiv:2605.17757, 2026.
\bibitem{kivi} Z.~Liu, J.~Yuan, H.~Jin, S.~Zhong, Z.~Xu, V.~Braverman, B.~Chen,
X.~Hu. KIVI: A tuning-free asymmetric 2bit quantization for KV cache.
\emph{ICML}, 2024. arXiv:2402.02750.
\bibitem{streaming} G.~Xiao, Y.~Tian, B.~Chen, S.~Han, M.~Lewis. Efficient
streaming language models with attention sinks. \emph{ICLR}, 2024.
arXiv:2309.17453.
\bibitem{kvquant} C.~Hooper, S.~Kim, H.~Mohammadzadeh, M.~W.~Mahoney,
Y.~S.~Shao, K.~Keutzer, A.~Gholami. KVQuant: Towards 10 million context length
LLM inference with KV cache quantization. \emph{NeurIPS}, 2024.
arXiv:2401.18079.
\bibitem{llama3} Llama Team, AI @ Meta (A.~Grattafiori, A.~Dubey, A.~Jauhri,
et al.). The Llama 3 herd of models. arXiv:2407.21783, 2024.
\bibitem{qwen25} Qwen Team (A.~Yang, B.~Yang, B.~Zhang, et al.). Qwen2.5
technical report. arXiv:2412.15115, 2024.
\bibitem{qwen3} Qwen Team (A.~Yang, A.~Li, B.~Yang, et al.). Qwen3 technical
report. arXiv:2505.09388, 2025.
\bibitem{gemma2} Gemma Team (M.~Riviere, S.~Pathak, P.~G.~Sessa, et al.).
Gemma 2: Improving open language models at a practical size.
arXiv:2408.00118, 2024.
\bibitem{yi} A.~Young, B.~Chen, C.~Li, et al. Yi: Open foundation models by
01.AI. arXiv:2403.04652, 2024.
\bibitem{stablelm} M.~Bellagente, J.~Tow, D.~Mahan, D.~Phung,
M.~Zhuravinskyi, R.~Adithyan, J.~Baicoianu, B.~Brooks, N.~Cooper, A.~Datta,
M.~Lee, E.~Mostaque, M.~Pieler, N.~Pinnaparju, P.~Rocha, H.~Saini, H.~Teufel,
N.~Zanichelli, C.~Riquelme. Stable LM 2 1.6B technical report.
arXiv:2402.17834, 2024.
\bibitem{starcoder2} A.~Lozhkov, R.~Li, L.~Ben~Allal, et al. StarCoder 2 and
The Stack v2: The next generation. arXiv:2402.19173, 2024.
\bibitem{deepseekllm} DeepSeek-AI (X.~Bi, D.~Chen, G.~Chen, et al.). DeepSeek
LLM: Scaling open-source language models with longtermism.
arXiv:2401.02954, 2024.
\bibitem{nemo} Mistral AI. Mistral NeMo, 2024.
\url{https://mistral.ai/news/mistral-nemo}
\bibitem{wikitext} S.~Merity, C.~Xiong, J.~Bradbury, R.~Socher. Pointer
sentinel mixture models. arXiv:1609.07843, 2016.
\bibitem{pg19} J.~W.~Rae, A.~Potapenko, S.~M.~Jayakumar, T.~P.~Lillicrap.
Compressive transformers for long-range sequence modelling.
arXiv:1911.05507, 2019.
\bibitem{glaive} Glaive AI. glaive-function-calling-v2, 2023.
\url{https://huggingface.co/datasets/glaiveai/glaive-function-calling-v2}
\bibitem{codeparrot} CodeParrot. codeparrot-clean, 2022.
\url{https://huggingface.co/datasets/codeparrot/codeparrot-clean}
\bibitem{wikipedia} Wikimedia Foundation. Wikipedia (Chinese) dump, 2023.
\url{https://huggingface.co/datasets/wikimedia/wikipedia}
\bibitem{openthoughts} OpenThoughts-114k reasoning traces, 2025.
\url{https://huggingface.co/datasets/open-thoughts/OpenThoughts-114k}
\end{thebibliography}
\end{document}